\documentclass{article}
\usepackage[dblblindworkshop,final]{simbiochem/neurips_2026}
\workshoptitle{2nd SIMBIOCHEM Workshop at NeurIPS 2026}

\usepackage[T1]{fontenc}    
\usepackage{url}            
\usepackage{booktabs}       
\usepackage{amsfonts}       
\usepackage{amsmath,amssymb,amsthm}
\usepackage{mathtools}
\usepackage{nicefrac}       
\usepackage{microtype}      
\usepackage{xcolor}         
\usepackage{multirow}
\usepackage{enumitem}
\usepackage{graphicx}
\usepackage[hidelinks]{hyperref}
\hypersetup{
  pdftitle={Cauchy-Riemann Regularization for Extrapolation and Structured Representations},
  pdfauthor={Marina Barannikov}
}
\newcounter{crresult}
\newcommand{\crresult}[3]{%
  \refstepcounter{crresult}\label{#2}%
  \paragraph{#1~\thecrresult\ (#3).}%
}

\newcommand{\C}{\mathbb{C}}

\title{Cauchy-Riemann Regularization for Extrapolation and Structured Representations}

\author{%
  Marina Barannikov\\
  Nanyang Technological University, Université Paris Dauphine PSL\\
  \texttt{marinami001@ntu.edu.sg}
}

\begin{document}

\maketitle

\begin{abstract}
Out-of-support extrapolation and controllable representation learning are usually treated as separate problems. Both require models to capture the constraints underlying the training distribution rather than only fit its observed support. Existing methods use smoothness, sparsity, orthogonality, or distribution-specific penalties, but their connection to the geometry of the distribution and the learned function class is often indirect. We ask whether classical complex analysis can provide design principles for distribution-agnostic geometric regularization. For maps \(f:\mathbb C^k\to\mathbb C^m\), the Cauchy--Riemann (CR) equations are equivalent to the vanishing of the Wirtinger conjugate derivative, \(\partial_{\bar z}f=0\). This constraint has two consequences. (1) In the holomorphic regime, analytic continuation restricts predictions outside the training support. (2) Locally, complex-linearity couples paired real--imaginary directions through orthogonality and matched scaling. We turn this condition into a differentiable regularizer for split-real neural networks. The same regularizer can therefore guide continuation and impose structure on learned representations. In particular, it promotes conformality by encouraging angle preservation and a common local scale within each coordinate pair, and it supports equivariance to transformations represented by complex multiplication. In sparse-landmark image registration, this geometric bias reduces held-out coordinate error and improves rendered-image PSNR for a conformal warp, while a non-conformal warp control reverses the bias benefit.

\end{abstract}

\section{Introduction}
Deep learning systems are often trained on finite observations and then used in
regimes where those observations no longer determine their behavior. In
regression, this creates an extension problem: minimizing empirical risk on a
finite sample does not identify a unique function outside the observed
support, since infinitely many functions can agree on all training inputs while
differing elsewhere. In representation learning, the analogous ambiguity lies
in the latent coordinate system: multiple encodings can achieve the same
reconstruction or likelihood objective while assigning incompatible meanings
to latent directions \citep{locatello2019challenging}.

This work asks whether classical complex analysis can provide such a structural inductive bias. We impose this bias by constraining the algebraic form of the derivatives. For a \(C^1\) map \(f:\mathbb{C}^k\to\mathbb{C}^m\), the Cauchy--Riemann equations are
equivalent to
\[
\partial_{\bar z}f=0,
\]
the vanishing of the Wirtinger conjugate derivative. This single differential condition has two consequences.

\emph{Off-support uniqueness.} If a function of one complex variable is holomorphic on a connected domain, then, by the identity theorem, values on a subset with an accumulation point in the domain determine the function on the entire domain \citep{ahlfors1979complex,conway1978functions}.

\emph{Local complex-linearity.} The differential is complex-linear: the derivative along each imaginary coordinate is determined by the corresponding real-coordinate derivative through a right-angle rotation, or a multiplication by \(i\). This implies orthogonality and equal scaling within each pair.

\begin{figure*}[!t]
\centering
\includegraphics[width=\textwidth]{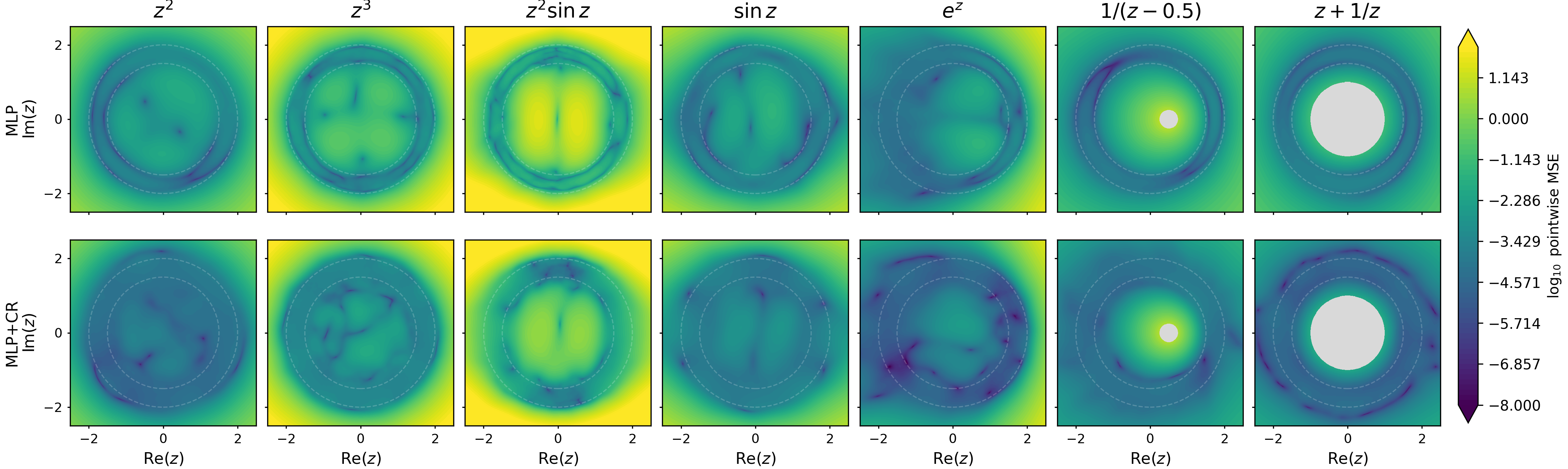}
\caption{Pointwise prediction error (\(\log_{10}\) MSE) for the seven targets in Table~\ref{tab:exp1-regions}, across two models. Dashed circles represent the training annulus, and gray areas mark the excluded disk around the pole at \(0.5\) and the solid cylinder.}
\label{fig:exp1-functions}
\end{figure*}

\section{Cauchy--Riemann regularization}
\subsection{Theory}
\label{sec:theory}

We separate the two consequences of the Cauchy--Riemann (CR) condition that we use in our experiments: analytic continuation in the holomorphic regime, and local geometric structure as the CR residual approaches zero. Let
\(G:\Omega\to\mathbb C^m\) be \(C^1\) on an open set \(\Omega\subset\mathbb C^d\). We decompose \(z_j=a_j+i b_j\) and define
\[
A_j(z)=\partial_{a_j}G(z),\qquad B_j(z)=\partial_{b_j}G(z),
\]
viewed as vectors in \(\mathbb R^{2m}\). Let \(\mathcal I\) denote blockwise multiplication by \(i\) on \(\mathbb R^{2m}\), which maps \((u_k,v_k)\) to \((-v_k,u_k)\), and define the local CR residual
\begin{equation}
\label{eq:rho-cr}
\rho_j(z):=\|B_j(z)-\mathcal I A_j(z)\|_2^2.
\end{equation}

\crresult{Proposition}{prop:wirtinger}{Wirtinger form}
For each coordinate \(z_j\),
\[
\rho_j(z)=4\left\|\frac{\partial G}{\partial \bar z_j}(z)\right\|_2^2.
\]
Hence \(\rho_j(z)=0\) for every \(j\) exactly when the conjugate Wirtinger derivative vanishes. The proof is in Appendix~\ref{app:proof-wirtinger}.

\paragraph{Analytic regime.}
Suppose \(f,g:\Omega\to\C\) are holomorphic on a connected open set and agree on \(S\subset\Omega\) with an accumulation point in \(\Omega\). Then \(f-g\) vanishes on \(S\), so the identity theorem gives \(f\equiv g\) on \(\Omega\) \cite[Ch.~3]{ahlfors1979complex}. The next proposition connects this result to the limit of a CR penalty.

\crresult{Proposition}{prop:limit}{Zero-residual limit}
Let \(\Omega\subset\mathbb C\) be connected and open, and let \((f_n)\) be uniformly bounded in \(W^{1,2}_{\mathrm{loc}}(\Omega)\). Suppose
\[
\|\partial_{\bar z}f_n\|_{L^2(K)}\to0
\quad\text{for every compact }K\subset\Omega,
\]
and \(f_n\rightharpoonup f\) weakly in \(W^{1,2}_{\mathrm{loc}}(\Omega)\). Then \(f\) has a holomorphic representative on \(\Omega\). If this representative agrees with a holomorphic target \(g\) on a subset with an accumulation point in \(\Omega\), then the representative equals \(g\) on \(\Omega\). The proof is in Appendix~\ref{app:proof-limit}.

Under these hypotheses, the zero-residual limit is holomorphic, and exact agreement identifies the continuation. For meromorphic targets, the statement applies on connected subdomains that exclude their poles.

\paragraph{Local geometry.}
The same differential condition also gives a local geometric constraint.

\crresult{Proposition}{prop:conformal}{Coordinate-plane conformality}
If \(\partial_{\bar z}G=0\) at \(z\), then for every paired coordinate \(j\),
\[
B_j(z)=\mathcal I A_j(z),\qquad
\langle A_j(z),B_j(z)\rangle=0,\qquad
\|A_j(z)\|_2=\|B_j(z)\|_2.
\]
Equivalently, for \(J_{G,j}(z)=[A_j(z)\;B_j(z)]\),
\[
J_{G,j}(z)^\top J_{G,j}(z)=\|A_j(z)\|_2^2 I_2.
\]
The real differential is complex-linear since \(D G(z)\,\mathcal I_d=\mathcal I_m\,D G(z)\). The proof is in Appendix~\ref{app:proof-conformal}.

Thus the differential acts as a scaled isometry on each real--imaginary coordinate plane where its restriction is nonzero. This means that locally, the CR constraint is compatible with transformations represented by complex multiplication. Experiment~3 tests whether this local bias promotes latent equivariance on the data manifold.

\crresult{Theorem}{thm:cr-geometry-bound}{CR residual geometry bound}
Let \(\rho_j(z)\) be defined by \eqref{eq:rho-cr}. Then
\[
\big|\langle A_j,B_j\rangle\big|
\le \min\{\|A_j\|_2,\|B_j\|_2\}\sqrt{\rho_j},
\qquad
\big|\|A_j\|_2-\|B_j\|_2\big|\le\sqrt{\rho_j}.
\]
If \(\Gamma_j=J_{G,j}^\top J_{G,j}\) and \(\|A_j\|_2^2+\|B_j\|_2^2>0\), then the scale-invariant conformality gap satisfies
\begin{equation}
\label{eq:confgap-bound}
\frac{\|\Gamma_j-\tfrac12\operatorname{tr}(\Gamma_j)I_2\|_F^2}{\|\Gamma_j\|_F^2}
\le
\frac{4\rho_j}{\|A_j\|_2^2+\|B_j\|_2^2}.
\end{equation}
The proof is in Appendix~\ref{app:proof-cr-bound}.

The theorem gives a finite-residual version of Proposition~\ref{prop:conformal}: the CR residual bounds the column inner product and the difference in column norms. The residual relative to derivative energy bounds the conformality gap used in Experiment~3. The same residual can also be evaluated per sample as a local deviation from complex-linear geometry. Experiment~2 tests it as an out-of-distribution (OOD) score.

\subsection{Method}

We use a split-real implementation in which the representation coordinates are paired into complex variables, while all network parameters and losses remain real-valued. Let
\(G_\phi:\mathbb R^{2d}\to\mathbb R^{2m}\) denote the map on which we impose
the complex structure. Its input and output coordinates are paired as
\[
z=(a_1,b_1,\ldots,a_d,b_d),\qquad z_j=a_j+i b_j,
\]
\[
G_\phi(z)=(u_1,v_1,\ldots,u_m,v_m),\qquad w_k=u_k+i v_k.
\]
In Experiments~1 and~4, \(G_\phi\) is the predictor and \(z=x\). In Experiments~2 and~3, it is one map inside an autoencoder \(H_\psi\circ G_\phi\circ E_\theta\), with \(z=E_\theta(x)\). The regularization applies to \(G_\phi\).

For each paired input coordinate, we use the two columns \(A_j(z)=\partial_{a_j}G_\phi(z)\) and \(B_j(z)=\partial_{b_j}G_\phi(z)\) of the real Jacobian. The
Cauchy--Riemann condition is \(B_j=\mathcal I A_j\), so we use the residual
\begin{equation}
\label{eq:cr-residual}
r_{\mathrm{CR},j}(z)=\frac{1}{m}\|B_j(z)-\mathcal I A_j(z)\|_2^2,
\qquad
\mathcal L_{\mathrm{CR}}
=\frac{1}{d}\sum_{j=1}^d\mathbb E_x[r_{\mathrm{CR},j}(z)].
\end{equation}
Equivalently, this is the squared norm of the Wirtinger conjugate derivative \(\partial_{\bar z}G_\phi\), up to a constant factor. In the analytic continuation experiment it pushes the predictor toward a holomorphic function class. In the representation experiments it encourages orthogonality and equal scaling within each real--imaginary pair.

The model is trained with \[
  \mathcal L=\mathcal L_{\mathrm{task}}+\lambda_{\mathrm{CR}}
\mathcal L_{\mathrm{CR}},
\] where \(\mathcal L_{\mathrm{task}}\) is the regression loss in Experiments~1 and~4 and the reconstruction loss in Experiments~2 and~3. At zero residual, this gives conformality on each coordinate plane wherever the restricted differential is nonzero.

We compute the required Jacobian once per batch with batched automatic differentiation. The residual therefore does not add an inference cost unless it is evaluated post hoc as a geometric score. Computational details are given in Appendix~\ref{app:compute}.

\section{Related work}

\paragraph{Complex-Valued Neural Networks}
Prior work on complex-valued deep learning has developed tools for training
with complex variables, including Wirtinger-calculus backpropagation, complex
layers, activation design, initialization, normalization, and implementation
toolchains \cite{barrachina2023theory, trabelsi2018deep, bassey2021cvnn}. Split activations, which apply real-valued
nonlinearities separately to the real and imaginary components, remain a
practical choice because boundedness and complex differentiability are
difficult to satisfy simultaneously
\cite{virtue2019complex, kim2003fully}. We also adopt a split-real
implementation but localize the complex constraint: selected bottleneck
coordinates are paired as complex variables, and only the intermediate map
\(G_\phi:\mathbb C^d\to\mathbb C^m\) is regularized by penalizing its
conjugate Wirtinger derivative, \(\partial G_\phi/\partial\bar z\)
\cite{barrachina2023theory, trabelsi2018deep, kim2003fully}.

\paragraph{Holomorphic Operator Learning}
Recent work explores the role of holomorphic structure in operator learning theory, including approximation and generalization bounds for holomorphic operators \citep{adcock2024optimal}. We use this literature as motivation for treating holomorphy as a function-class restriction. Holomorphic networks have also been used for plane linear elasticity \citep{calafa2024pihnn}, and a CR penalty has been used to fit holomorphic vector fields in neural ODEs \citep{karn2026holomorphic}. We apply the penalty to predictors and to a chosen map inside an autoencoder.

\paragraph{Jacobian-Based Regularization}
Jacobian-based regularization controls sensitivity, robustness, and representation geometry by penalizing the input--output Jacobian or layerwise derivative surrogates \cite{hoffman2019robust, Novak2018Sensitivity}. Some related orthogonality constraints control the singular values of weights or Jacobians to improve conditioning or encourage local isometry \cite{Huang2020Controllable, Pennington2017Resurrecting}. Other approaches constrain derivatives to encourage disentangled representations: the Hessian penalty suppresses cross-coordinate interactions, while Jacobian $L_1$ regularization encourages sparse differential structure \cite{peebles2020hessian, rhodes2021local}. Geometry-preserving autoencoders instead penalize distortion of the decoder-induced metric through isometric or conformal objectives \cite{lee2022regularized}. The CR penalty we introduce ties the change of latent map $G_\phi$ to changes in each real--imaginary coordinate pair. It encourages the derivative along the imaginary coordinate to equal the derivative along the real coordinate multiplied by $i$. At zero residual, these derivatives are orthogonal and have equal norm. Each coordinate plane is therefore mapped conformally wherever its differential is nonzero, so angles are preserved and all directions in that plane share the same scale factor.

\paragraph{Equivariant Representation Learning}
Equivariance encodes known physical symmetries in learned representations. There are two lines of work, group-equivariant architectures \cite{cohen2016group, satorras2021en} and soft regularizations for approximate symmetries \cite{kim2023soft}, that restrict the admissible representation without specifying the target function. In molecular and materials learning, Euclidean symmetries provide such prior knowledge and can improve data efficiency \cite{satorras2021en, batzner2022nequip}. Our method relates to the second line of work. We use the Cauchy--Riemann residual as a soft differential constraint for complex multiplication, which corresponds to rotation and scaling in a complex plane. At zero CR residual, the differential satisfies $D G_\phi(z)[c\,\delta z]=c\,D G_\phi(z)[\delta z]$: rotating and scaling a tangent perturbation produces the same rotation and scaling of its image. On each real--imaginary coordinate plane, this gives conformality wherever the restriction of the differential is nonzero. We can relate the parameters of complex multiplication to physical quantities described by amplitude and phase. We constrain only $G_\phi$, leaving the encoder and decoder free to represent more general data geometry. Experiment~3 shows that CR regularization improves latent equivariance to rotations and scalings on held-out compositions, up to complex conjugation. It also reduces the local conformality gap of $G_\phi$.

\section{Experiments}
\label{sec:experiments}

We conduct experiments to test the claims of Section~\ref{sec:theory} at different distances from the analytic ideal. Additional details are in Appendices~\ref{app:dataset}--\ref{app:compute}.

\subsection{Experiment 1: Analytic continuation of holomorphic targets}
\label{sec:exp1}

Motivated by Proposition~\ref{prop:limit}, we test whether the CR penalty improves out-of-support regression.

\paragraph{Experimental setup.}
Training points are drawn from an annulus of the complex plane \(\mathcal A=\{z:r_{\mathrm{in}}\le|z|\le r_{\mathrm{out}}\}\). We evaluate on three regions of a fixed grid: the interior disk, the annulus, and the exterior. The baseline minimizes mean squared error (MSE) against the true complex coordinates of the output. MLP+CR adds the penalty in Eq.~\eqref{eq:cr-residual}. We evaluate seven targets: \(z^2\), \(z^3\), \(z^2\sin z\), \(\sin z\), \(e^z\), the meromorphic \(1/(z-0.5)\), and \(z+1/z\). We exclude a disk of radius \(0.25\) around the pole at \(0.5\) and the solid cylinder \(|z|<1\) for \(z+1/z\).

\paragraph{Results.}
CR regularization improves mean off-support MSE in all but one comparison (Table~\ref{tab:exp1-regions}). For \(z^2\sin z\), it lowers interior MSE from \(6.58\) to \(0.431\), while exterior MSE stays close to the baseline (\(133\) with CR and \(129\) for the MLP).

\begin{table*}[t]
\caption{Analytic continuation results, mean \(\pm\) standard deviation over three seeds. Annulus MSE is multiplied by \(100\) for readability.}
\label{tab:exp1-regions}
\centering
\scriptsize
\setlength{\tabcolsep}{6pt}
\begin{tabular}{llccc}
\toprule
Target & Model & Annulus MSE \((100\times)\) \(\downarrow\) & Interior MSE \(\downarrow\) & Exterior MSE \(\downarrow\) \\
\midrule
\multirow{2}{*}{\(z^2\)}
 & MLP & \(0.0230\pm0.0090\) & \(3.47\mathrm{e}{-3}\pm3.20\mathrm{e}{-4}\) & \(2.38\mathrm{e}{-1}\pm4.02\mathrm{e}{-3}\) \\
 & MLP+CR & \(\mathbf{0.0060\pm0.0030}\) & \(\mathbf{8.00\mathrm{e}{-5}\pm1.00\mathrm{e}{-5}}\) & \(\mathbf{6.16\mathrm{e}{-2}\pm6.80\mathrm{e}{-4}}\) \\
\addlinespace
\multirow{2}{*}{\(z^3\)}
 & MLP & \(0.185\pm0.064\) & \(4.92\mathrm{e}{-2}\pm1.02\mathrm{e}{-2}\) & \(17.1\pm0.148\) \\
 & MLP+CR & \(\mathbf{0.075\pm0.029}\) & \(\mathbf{9.58\mathrm{e}{-3}\pm5.68\mathrm{e}{-3}}\) & \(\mathbf{9.00\pm0.240}\) \\
\addlinespace
\multirow{2}{*}{\(z^2\sin z\)}
 & MLP & \(\mathbf{1.84\pm0.423}\) & \(6.58\pm1.21\) & \(\mathbf{129\pm6.10}\) \\
 & MLP+CR & \(2.16\pm0.525\) & \(\mathbf{0.431\pm0.0342}\) & \(133\pm1.31\) \\
\addlinespace
\multirow{2}{*}{\(\sin z\)}
 & MLP & \(0.0251\pm0.0069\) & \(4.62\mathrm{e}{-3}\pm8.16\mathrm{e}{-4}\) & \(5.38\mathrm{e}{-1}\pm1.89\mathrm{e}{-2}\) \\
 & MLP+CR & \(\mathbf{0.0116\pm0.0040}\) & \(\mathbf{3.27\mathrm{e}{-4}\pm9.84\mathrm{e}{-5}}\) & \(\mathbf{3.22\mathrm{e}{-1}\pm1.50\mathrm{e}{-2}}\) \\
\addlinespace
\multirow{2}{*}{\(e^z\)}
 & MLP & \(0.0350\pm0.0140\) & \(2.82\mathrm{e}{-3}\pm5.08\mathrm{e}{-4}\) & \(1.23\pm0.0447\) \\
 & MLP+CR & \(\mathbf{0.0121\pm0.0148}\) & \(\mathbf{2.75\mathrm{e}{-4}\pm8.07\mathrm{e}{-5}}\) & \(\mathbf{0.750\pm0.0184}\) \\
\addlinespace
\multirow{2}{*}{\(1/(z-0.5)\)}
 & MLP & \(0.0123\pm0.0024\) & \(0.366\pm0.0110\) & \(3.39\mathrm{e}{-2}\pm1.71\mathrm{e}{-3}\) \\
 & MLP+CR & \(\mathbf{0.00962\pm0.00233}\) & \(\mathbf{0.249\pm0.0131}\) & \(\mathbf{1.08\mathrm{e}{-3}\pm2.17\mathrm{e}{-4}}\) \\
\addlinespace
\multirow{2}{*}{\(z+1/z\)}
 & MLP & \(0.0119\pm0.0011\) & \(1.11\mathrm{e}{-2}\pm8.77\mathrm{e}{-4}\) & \(2.02\mathrm{e}{-2}\pm2.20\mathrm{e}{-3}\) \\
 & MLP+CR & \(\mathbf{0.00363\pm0.00123}\) & \(\mathbf{1.39\mathrm{e}{-3}\pm1.14\mathrm{e}{-4}}\) & \(\mathbf{7.94\mathrm{e}{-4}\pm1.03\mathrm{e}{-4}}\) \\
\bottomrule
\end{tabular}
\end{table*}

To see how the gain changes farther from the annulus, we evaluate four targets out to \(|z|=5\). The exterior MSE gain approaches one for \(\sin z\) and \(e^z\), while it remains between \(8.13\times\) and \(14.4\times\) for the two meromorphic targets (Table~\ref{tab:exp1-distance}). When we change the training annulus, CR still lowers mean exterior MSE for all four targets on both alternative splits (Table~\ref{tab:exp1-splits}).

\subsection{Experiment 2: Geometric OOD identification on a controlled image manifold}
\label{sec:ood}

Our second experiment tests whether the CR residual adds information for identifying out-of-distribution samples.

\paragraph{Experimental setup.}
The data are the heart subset of dSprites \citep{matthey2017dsprites}, where an image is characterized by its orientation, scale, and position. We hold out cells of the orientation--scale grid at the center position (composition), and consider two further shifts, position alone and both factors jointly. The residual in Eq.~\eqref{eq:cr-residual} can be evaluated post hoc from the Jacobian of the latent map. On the same baseline autoencoder, we compare the reconstruction BCE, the CR residual, and the sum of the two log scores standardized on in-distribution (ID) validation images.

\begin{figure}[t]
\centering
\includegraphics[width=\linewidth]{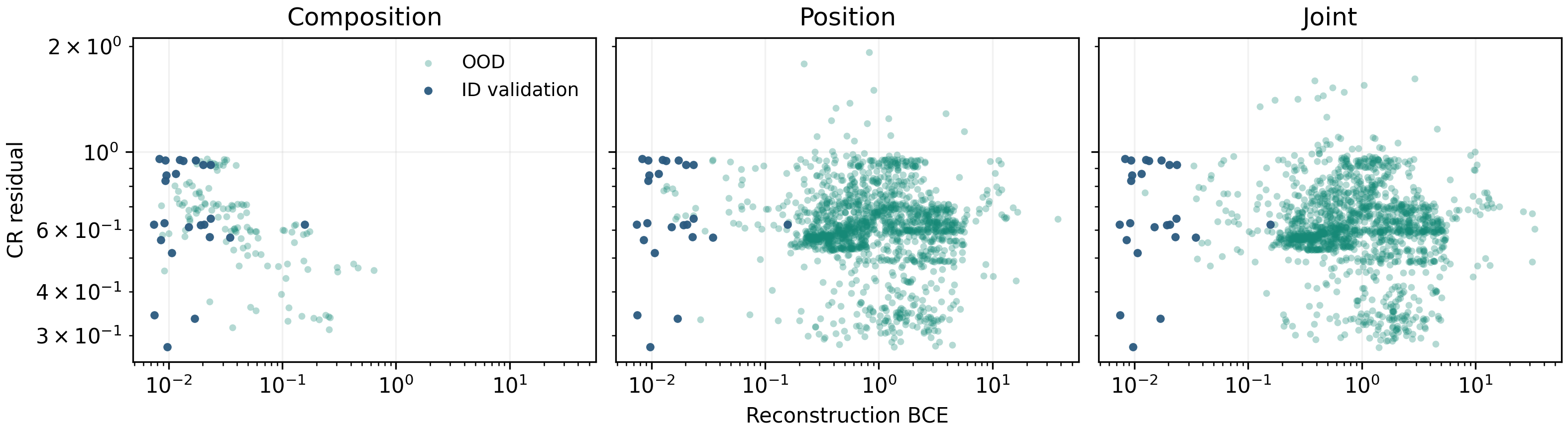}
\caption{Reconstruction BCE and CR residual for the autoencoder in logarithmic scale}
\label{fig:exp2-ood}
\end{figure}

\paragraph{Results.}
Figure~\ref{fig:exp2-ood} shows the distribution of the two scores for each shift. Reconstruction BCE has the highest mean AUROC and balanced average precision in all three shifts (Table~\ref{tab:exp2-ood}). For composition, its AUROC is \(0.822\), compared with \(0.766\) for the combined score. Reconstruction BCE exceeds \(0.99\) for the position and joint shifts, compared with \(0.969\) and \(0.970\) for the combined score.

\begin{table}[t]
\caption{OOD detection on the baseline AE, mean \(\pm\) standard deviation over three runs. AP denotes average precision. FPR95 denotes the false positive rate at 95\% OOD recall.}
\label{tab:exp2-ood}
\centering
\small
\begin{tabular}{llccc}
\toprule
Shift & Score & AUROC \(\uparrow\) & AP \(\uparrow\) & FPR95 \(\downarrow\) \\
\midrule
Composition & BCE & \(0.822\pm0.048\) & \(0.817\pm0.062\) & \(0.639\pm0.168\) \\
 & CR residual & \(0.487\pm0.076\) & \(0.517\pm0.073\) & \(0.944\pm0.048\) \\
 & Combined & \(0.766\pm0.042\) & \(0.757\pm0.051\) & \(0.792\pm0.072\) \\
\addlinespace
Position & BCE & \(0.997\pm0.002\) & \(0.998\pm0.001\) & \(0.000\pm0.000\) \\
 & CR residual & \(0.406\pm0.100\) & \(0.485\pm0.080\) & \(0.972\pm0.048\) \\
 & Combined & \(0.969\pm0.046\) & \(0.966\pm0.052\) & \(0.125\pm0.182\) \\
\addlinespace
Joint & BCE & \(0.998\pm0.001\) & \(0.999\pm0.001\) & \(0.000\pm0.000\) \\
 & CR residual & \(0.402\pm0.098\) & \(0.486\pm0.075\) & \(0.972\pm0.048\) \\
 & Combined & \(0.970\pm0.046\) & \(0.967\pm0.052\) & \(0.125\pm0.182\) \\
\bottomrule
\end{tabular}
\end{table}

\subsection{Experiment 3: Conformal alignment of Gabor atoms and complex multiplication}
\label{sec:gabor}

We study whether the CR regularizer preserves conformal structure on a representation learning problem with amplitude and phase factors. These factors act on the signal by complex multiplication.

\paragraph{Experimental setup.}
Each data point is a Gabor atom \(w(t)=e^{-(t-t_0)^2/(2\sigma^2)}e^{i\omega t}\) with fixed window, multiplied by one complex number \(\zeta=ae^{i\varphi}\),
\[
x(t)=a\,e^{i\varphi}\,w(t),\qquad\text{stored as }(\operatorname{Re}x,\operatorname{Im}x).
\]
Thus, a signal is entirely characterized by an amplitude \(a\) and a phase \(\varphi\). Evenly spaced amplitudes and phases give concentric circles in the \(\zeta\)-plane. We train four autoencoders that differ only in the regularizer applied on the complex map. Both evaluations use the full circle \(\varphi\in[0,2\pi)\), with combinations of amplitude and phase held out.

\begin{figure*}[t]
\centering
\includegraphics[width=\textwidth]{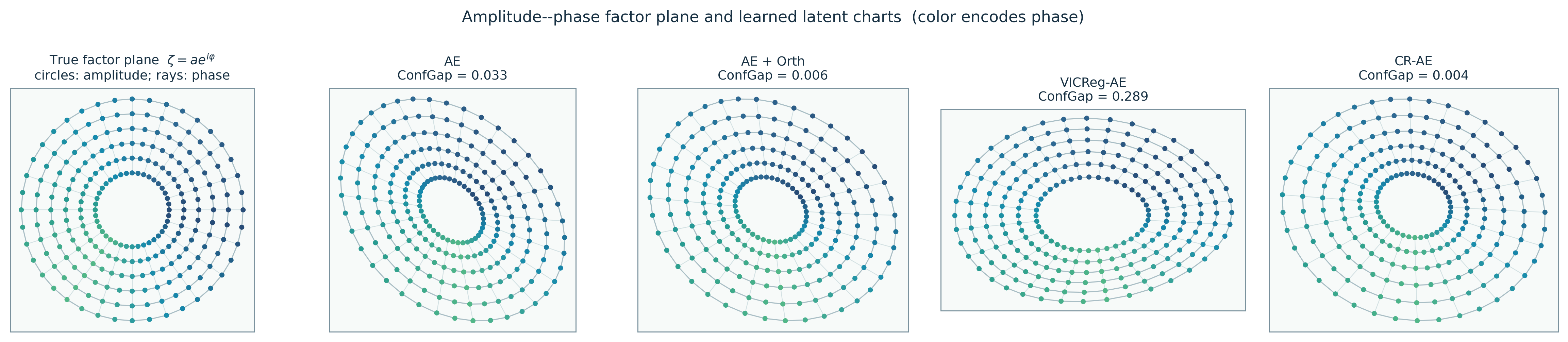}
\caption{Amplitude--phase plane and encoder reconstructions. The circles represent the amplitude ; rays and color represent the phase.}
\label{fig:exp3-chart}
\end{figure*}

\paragraph{Equivariance.}
For \(g=s e^{i\alpha}\in\mathbb C^*\), the equivariance property is \(E_\theta(g\cdot x)\approx g\cdot E_\theta(x)\). Scaling and rotating the input should update the latent in the same way. The parameters are known, so the transformation between an anchor \(i\) and a target \(j\) is \(g=\zeta_j/\zeta_i\). We measure wrapped phase error and relative magnitude error on held-out compositions. After centering, we compare both \(g\cdot z_i\) and \(\bar g\cdot z_i\) with \(z_j\) and keep the lower mean phase error, since the orientation of the latent is unconstrained. CR-AE has the lowest mean errors and the smallest standard deviations across runs (Table~\ref{tab:exp3-equiv}).

\begin{table}[t]
\caption{Held-out \(\mathbb C^*\)-equivariance error up to complex conjugation, mean \(\pm\) standard deviation over five seeds.}
\label{tab:exp3-equiv}
\centering
\small
\begin{tabular}{lcc}
\toprule
Model & Phase (degrees) \(\downarrow\) & Magnitude (\%) \(\downarrow\) \\
\midrule
AE & \(4.73\pm1.88\) & \(8.99\pm2.28\) \\
AE+Orth & \(4.38\pm2.11\) & \(8.43\pm2.28\) \\
VICReg-AE & \(10.61\pm1.60\) & \(15.85\pm3.57\) \\
CR-AE & \(\mathbf{3.66\pm0.80}\) & \(\mathbf{7.88\pm1.15}\) \\
\bottomrule
\end{tabular}
\end{table}

\paragraph{Local conformality.}
The complex map is conformal at a latent point when its nonzero Jacobian is a similarity, so its columns \(A=\partial G_\phi/\partial\!\operatorname{Re}z\) and \(B=\partial G_\phi/\partial\!\operatorname{Im}z\) are orthogonal and equal in norm. With \(\Gamma\) their \(2\times2\) Gram matrix, we report the squared distance to its nearest isotropic matrix, normalized by \(\|\Gamma\|_F^2+10^{-8}\). Theorem~\ref{thm:cr-geometry-bound} bounds the ratio before adding \(10^{-8}\). CR-AE has the smallest mean gap on seen and held-out combinations (Table~\ref{tab:exp3-conf}), and its ID gap is lower than VICReg-AE's across the map widths \(m\in\{8,16,32\}\) (Table~\ref{tab:exp3-width}).

\subsection{Experiment 4: Sparse-landmark conformal image warping}
\label{sec:exp4}

\begin{figure}[!htbp]
\centering
\includegraphics[width=0.86\linewidth]{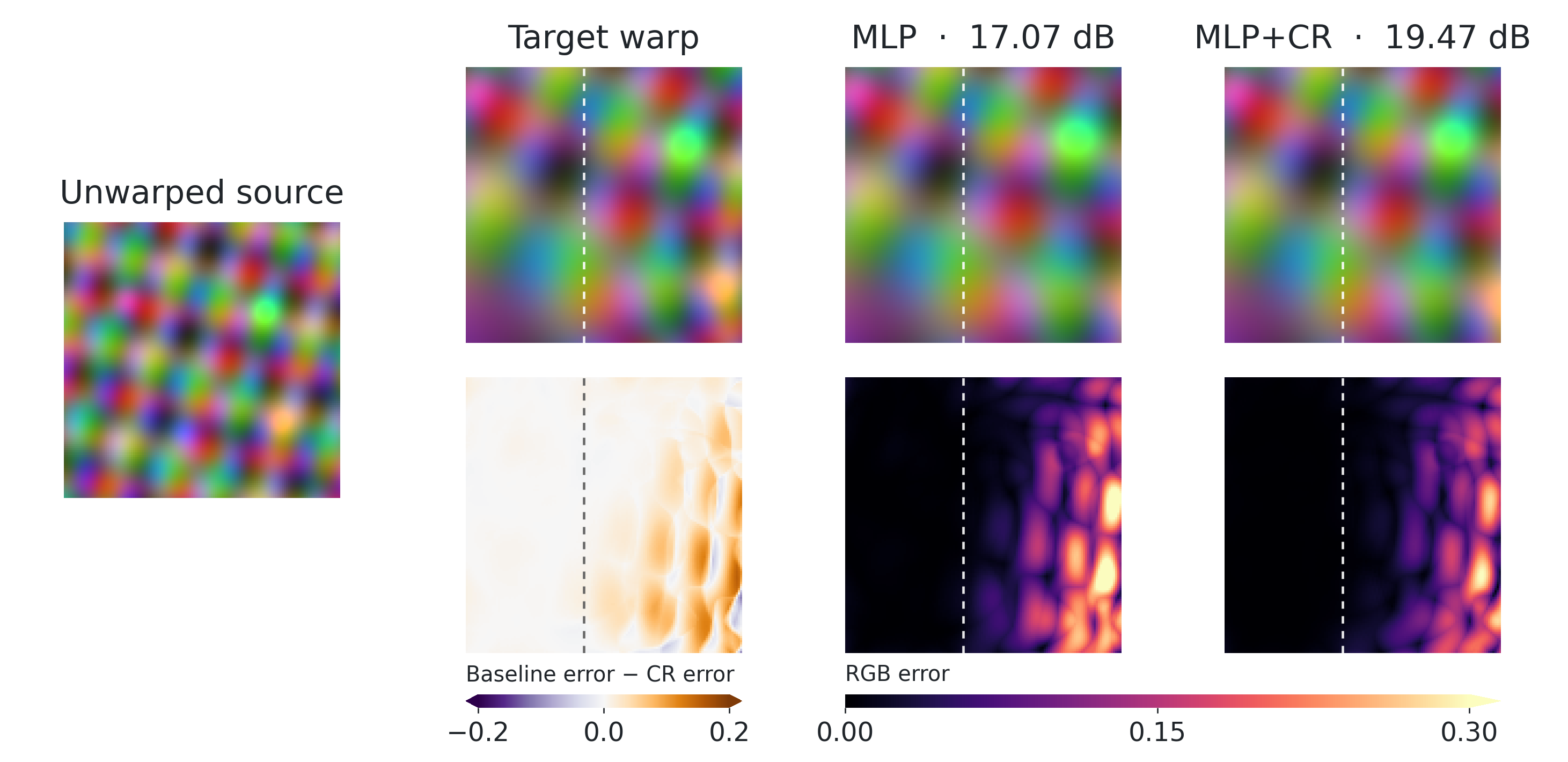}
\small
\caption{Source image, target warp, and model predictions. Dashed lines delimitate the held-out region on the right.}
\label{fig:exp4-warp}
\end{figure}

The previous experiment measures the geometry of an internal representation. We next test whether preserving conformality can improve an image prediction. We formulate sparse-landmark registration as learning a backward coordinate warp \(W:\C\to\C\). The target is the nonlinear holomorphic polynomial
\[
W^*(z)=(0.08-0.05i)+0.72z+(0.14+0.08i)z^2+(0.03-0.04i)z^3.
\]
All models use the same real residual MLP (three width-64 \(\tanh\) layers and an identity skip). Coordinate correspondences and regularizer evaluation points are restricted to the observed strip \(\operatorname{Re}z\leq-0.12\); no labeled or unlabeled coordinates from the held-out region are used during training. We fit 320 landmark correspondences, use 768 regularizer points, and evaluate densely on \(\operatorname{Re}z>-0.12\). We use the predicted coordinates to bilinearly warp a fixed multiscale image (Figure~\ref{fig:exp4-warp}).

We report dense endpoint error, image PSNR, and a finite-radius conformality test. For the latter, we construct 60-degree triangles with side length \(0.035\) in six orientations and measure the absolute change of an initially 60-degree angle. Table~\ref{tab:exp4-warp} shows that CR improves all three held-out outcomes in every paired run. Relative to the baseline, it lowers endpoint error by \(20.0\%\), raises image PSNR by \(1.54\) dB, and lowers finite-angle distortion by \(24.1\%\). The paired \(t\)-test values are \(p=.0047,.0059,.0203\), respectively.

\begin{table}[t]
\begin{minipage}[t]{0.434\linewidth}
\small\raggedright
\caption{Complex-map conformality gap.\newline Mean \(\pm\) SD over five seeds.}
\label{tab:exp3-conf}
\centering
\setlength{\tabcolsep}{1.5pt}
\vspace{-8pt}
\raisebox{-\height}{\scalebox{0.90}{%
\begin{tabular*}{\dimexpr\linewidth/9*10\relax}{@{\extracolsep{\fill}}lcc@{}}
\toprule
Model & Seen \(\downarrow\) & Held-out \(\downarrow\) \\
\midrule
AE & \(0.0294\pm0.0144\) & \(0.0380\pm0.0189\) \\
AE+Orth & \(0.0134\pm0.0099\) & \(0.0169\pm0.0132\) \\
VICReg-AE & \(0.2863\pm0.0507\) & \(0.2946\pm0.0382\) \\
CR-AE & \(\mathbf{0.0048\pm0.0015}\) & \(\mathbf{0.0068\pm0.0014}\) \\
\bottomrule
\end{tabular*}}}
\end{minipage}\hfill
\begin{minipage}[t]{0.535\linewidth}
\small\raggedright
\caption{Held-out image warping.\newline Mean \(\pm\) SD over five seeds.}
\label{tab:exp4-warp}
\centering
\setlength{\tabcolsep}{2pt}
\vspace{-8pt}
\raisebox{-\height}{\scalebox{0.90}{%
\begin{tabular*}{\dimexpr\linewidth/9*10\relax}{@{\extracolsep{\fill}}lccc@{}}
\toprule
Model & Endpoint \(\downarrow\) & PSNR (dB) \(\uparrow\) & Angle (\(^\circ\)) \(\downarrow\) \\
\midrule
MLP & \(0.0641\pm0.0035\) & \(17.59\pm0.57\) & \(3.53\pm0.36\) \\
MLP+Orth & \(0.0664\pm0.0070\) & \(17.28\pm0.79\) & \(4.23\pm0.67\) \\
MLP+CR & \(\mathbf{0.0513\pm0.0024}\) & \(\mathbf{19.13\pm0.34}\) & \(\mathbf{2.68\pm0.48}\) \\
\bottomrule
\end{tabular*}}}
\end{minipage}
\end{table}

To test how the result depends on the target geometry, we repeat the protocol after adding an anti-holomorphic term \(0.24\bar z\) to \(W^*\). CR then makes the learned warp more angle-preserving: angle error decreases from \(17.94^\circ\) to \(7.83^\circ\). At the same time, endpoint error increases from \(0.0717\) to \(0.3478\), and PSNR falls from \(17.02\) to \(12.86\) dB.

\section{Scientific applications and limitations}
\label{sec:limitations}

For planar, incompressible, irrotational flow past a cylinder, the velocity potential and stream function are the real and imaginary parts of a holomorphic potential on the fluid domain. The flow equations therefore tell us both which outputs to pair and where the penalty applies. In Figure~\ref{fig:exp1-physics}, we fit analytic targets from a restricted region. With sparse measurements, the same setup would let us fit the potential or its derivatives where measurements are available and evaluate the residual elsewhere in the fluid. The complex potentials in plane linear elasticity give a second example in which the equations specify the pairing \citep{calafa2024pihnn}.

When the pairing comes from a known transformation, the regularized map should carry that transformation into its output. An overall phase change in complex MRI, for example, rotates each pair of real and imaginary \(k\)-space components \citep{pruessmann1999sense}. A feature map that retains this phase is a candidate for CR regularization, since its local response should respect the same rotation. The recovered fringe amplitude in coherent interferometry offers a similar pairing when the reference is fixed and the measurement is linear in the field. Our Gabor construction isolates this action by holding the signal template fixed and varying a complex gain. How to choose pairs when no such transformation is known remains open.

The usefulness of CR regularization depends on how well the chosen coordinate pairs reflect a meaningful complex structure. The non-conformal control in Experiment~4 illustrates the cost of imposing a mismatched prior. Even for a conformal target, the effect on task error depends on the regularization weight. In an additional M\"obius-warp check, CR reduced finite-angle distortion with no gain in image PSNR at the tested weight. Model approximation and regularization selection therefore remain important. Our guarantees describe local changes in the regularized map, so extending them to finite transformations of the full model requires additional assumptions. For extrapolation, analytic uniqueness leaves open the question of stability. Accurate predictions from finite, noisy data also require control over how fitting errors grow beyond the observed region. Finally, computing the required derivatives adds to training cost, even when using a stochastic estimate (Appendix~\ref{app:stochastic-estimation}). The experiments use controlled data, and transfer to measured scientific data remains open.

\section{Conclusion}

We use complex analysis to constrain how learned maps respond to small changes. In one complex variable, zero CR residual throughout the domain gives holomorphy, so exact agreement with a holomorphic target on a set with an interior accumulation point fixes the continuation.

At zero residual, rotating or scaling a small perturbation does the same to its first-order response. Our bound relates the conformality gap to the residual relative to derivative energy, and the penalty lowers this gap on held-out amplitude--phase combinations. In sparse-landmark registration, lower angle error accompanies better predictions for the conformal warp. The anti-holomorphic term reverses the prediction gains.

\clearpage
\appendix
\section*{Appendix}

\section{Proofs}
\label{app:proofs}

We write \(\mathcal I_d\) and \(\mathcal I_m\) for blockwise multiplication by \(i\) on the input and output spaces. In expressions involving only output vectors, we write \(\mathcal I=\mathcal I_m\). It is orthogonal and skew-symmetric, so \(\|\mathcal I v\|_2=\|v\|_2\), \(\mathcal I^\top=-\mathcal I\), and \(\langle v,\mathcal I v\rangle=0\).

\subsection{Proof of Proposition~1 (Wirtinger form)}
\label{app:proof-wirtinger}

Write the \(k\)-th output coordinate as \(G_k=u_k+i v_k\). By the definition of the conjugate Wirtinger derivative \citep{kreutzdelgado2009complex},
\[
2\frac{\partial G_k}{\partial\bar z_j}
=\left(\frac{\partial u_k}{\partial a_j}-\frac{\partial v_k}{\partial b_j}\right)
+i\left(\frac{\partial v_k}{\partial a_j}+\frac{\partial u_k}{\partial b_j}\right).
\]
The corresponding block of \(B_j-\mathcal I A_j\) is
\[
\left(
\frac{\partial u_k}{\partial b_j}+\frac{\partial v_k}{\partial a_j},
\frac{\partial v_k}{\partial b_j}-\frac{\partial u_k}{\partial a_j}
\right).
\]
Under the identification of the coordinate pair with a complex number, this block equals \(-2i\,\partial_{\bar z_j}G_k\). Summing its squared norm over the output pairs gives
\[
\|B_j-\mathcal I A_j\|_2^2
=4\left\|\frac{\partial G}{\partial\bar z_j}\right\|_2^2.
\]
\(\square\)

\subsection{Proof of Proposition~2 (zero-residual limit)}
\label{app:proof-limit}

Fix \(\varphi\in C_c^\infty(\Omega)\) and let \(K=\operatorname{supp}\varphi\). Weak convergence in \(W^{1,2}_{\mathrm{loc}}\) implies weak convergence of the first derivatives, hence
\[
\langle\partial_{\bar z}f_n,\varphi\rangle
\longrightarrow
\langle\partial_{\bar z}f,\varphi\rangle.
\]
On the other hand, Cauchy--Schwarz gives
\[
|\langle\partial_{\bar z}f_n,\varphi\rangle|
\le
\|\partial_{\bar z}f_n\|_{L^2(K)}\,\|\varphi\|_{L^2(K)}
\longrightarrow0.
\]
Thus \(\partial_{\bar z}f=0\) distributionally. Since \(f\in W^{1,2}_{\mathrm{loc}}(\Omega)\subset L^1_{\mathrm{loc}}(\Omega)\), Weyl's lemma for the Cauchy--Riemann operator implies that \(f\) has a holomorphic representative \citep{hormander1990complex}. If that representative agrees with a holomorphic \(g\) on a subset with an accumulation point in the connected domain \(\Omega\), the identity theorem gives equality throughout \(\Omega\) \citep{ahlfors1979complex}. \(\square\)

\subsection{Proof of Proposition~3 (local conformality)}
\label{app:proof-conformal}

For each output coordinate \(G_k=u_k+i v_k\), the equations \(\partial_{\bar z_j}G_k=0\) are
\[
\frac{\partial u_k}{\partial a_j}=\frac{\partial v_k}{\partial b_j},
\qquad
\frac{\partial u_k}{\partial b_j}=-\frac{\partial v_k}{\partial a_j}.
\]
Stacking the paired real coordinates gives \(B_j=\mathcal I A_j\). Since \(\mathcal I\) is orthogonal and skew-symmetric,
\[
\langle A_j,B_j\rangle
=\langle A_j,\mathcal I A_j\rangle=0,
\qquad
\|B_j\|_2=\|A_j\|_2.
\]
Therefore, with \(J_{G,j}=[A_j\;B_j]\),
\[
J_{G,j}^\top J_{G,j}=\|A_j\|_2^2 I_2.
\]
Applying the same relation to every coordinate pair is exactly the real-matrix identity \(D G(z)\mathcal I_d=\mathcal I_m D G(z)\), i.e. complex-linearity of the differential. \(\square\)

\subsection{Proof of Theorem~4 (CR residual geometry bound)}
\label{app:proof-cr-bound}

Fix \(j\), and write \(A=A_j(z)\), \(B=B_j(z)\), \(E=B-\mathcal I A\), and \(\rho=\|E\|_2^2\). Since \(\langle A,\mathcal I A\rangle=0\),
\[
|\langle A,B\rangle|
=|\langle A,E\rangle|
\le \|A\|_2\sqrt\rho.
\]
Also \(A=\mathcal I E-\mathcal I B\), so \(\langle A,B\rangle=\langle\mathcal I E,B\rangle\) and
\[
|\langle A,B\rangle|\le\|B\|_2\sqrt\rho.
\]
Taking the smaller bound gives the stated bound on the inner product. Since \(\mathcal I\) is an isometry, the reverse triangle inequality gives
\[
\big|\|A\|_2-\|B\|_2\big|
=\big|\|\mathcal I A\|_2-\|B\|_2\big|
\le\|B-\mathcal I A\|_2=\sqrt\rho.
\]

For the conformality gap, set \(a=\|A\|_2\), \(b=\|B\|_2\), and \(c=\langle A,B\rangle\). Then
\[
\Gamma=\begin{pmatrix}a^2&c\\c&b^2\end{pmatrix},
\qquad
\left\|\Gamma-\tfrac12\operatorname{tr}(\Gamma)I_2\right\|_F^2
=\tfrac12(a^2-b^2)^2+2c^2.
\]
The two bounds above imply
\[
|a^2-b^2|\le(a+b)\sqrt\rho,
\qquad
|c|\le\min\{a,b\}\sqrt\rho.
\]
Hence
\[
\left\|\Gamma-\tfrac12\operatorname{tr}(\Gamma)I_2\right\|_F^2
\le
\rho\left[\tfrac12(a+b)^2+2\min\{a,b\}^2\right]
\le2\rho(a^2+b^2).
\]
Moreover,
\[
\|\Gamma\|_F^2=a^4+b^4+2c^2
\ge a^4+b^4
\ge\tfrac12(a^2+b^2)^2.
\]
Dividing proves \eqref{eq:confgap-bound}. \(\square\)

\section{Experimental details}
\label{app:dataset}

\subsection{Experiment 1: analytic continuation}

\paragraph{Data.} Training points are complex numbers sampled from the annulus \(1.5\le|z|\le2.0\). At each training step we draw 500 points, uniform in radius and angle.

\paragraph{Model.} The predictor is a split-ELU MLP with two hidden layers of width 512, mapping \(\mathbb R^2\to\mathbb R^2\). ELU is applied separately to the real and imaginary halves at each hidden layer.

\paragraph{Training.} We use Adam, learning rate \(2\times10^{-4}\), for 6000 steps, with no weight decay. The baseline model minimizes MSE against the raw target. The CR model minimizes MSE plus the CR residual, Eq.~\eqref{eq:cr-residual}, with weight \(\lambda_{\mathrm{CR}}=1.5\). We repeat each (target, mode) pair with three seeds and report the mean and standard deviation over runs.

\paragraph{Evaluation regions.} Interior, annulus, and exterior are scored on a fixed \(500\times500\) grid over the square \([-2.5,2.5]^2\), masked by \(|z|<1.5\), \(1.5\le|z|\le2.0\), and \(|z|>2.0\). The exterior region reaches \(|z|=2.5\sqrt2\approx3.54\) at the corners.

\begin{figure}[htbp]
\centering
\includegraphics[width=0.72\linewidth]{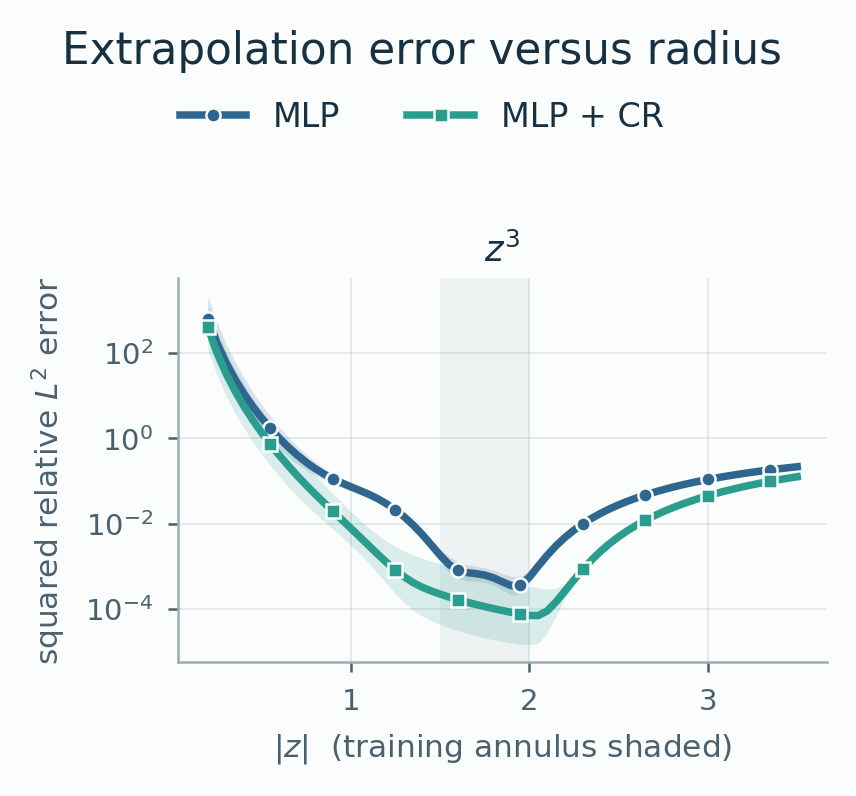}
\caption{Squared relative \(L^2\) error for \(z^3\) versus radius. Lines show geometric means over three runs, and shading gives one standard deviation in log space. The gray band marks the training annulus.}
\label{fig:exp1-z3-distance}
\end{figure}

\paragraph{Distance sweep.} For the distance sweep we evaluate \(\sin z\), \(e^z\), \(1/(z-0.5)\), and \(z+1/z\) on concentric rings out to \(|z|=5\), using 2000 angle-uniform points per ring. Figure~\ref{fig:exp1-z3-distance} shows a separate \(z^3\) sweep from \(|z|=0.2\) to \(3.5\), using checkpoints trained on the RMS-normalized target.

\paragraph{Split ablation.} For Table~\ref{tab:exp1-splits} we retrain on four targets (\(\sin z\), \(e^z\), \(1/(z-0.5)\), \(z+1/z\)) on a shifted annulus and a narrower annulus, \([1.0,1.5]\) and \([1.75,2.0]\), with every other setting unchanged. Interior, annulus, and exterior are redefined relative to each model's own training annulus.

\subsection{Experiment 2: Geometric OOD scoring}

\paragraph{Data and splits.} The centered grid of \(64\times64\) dSprites hearts contains 6 scales and 40 orientations at position \((16,16)\) of the \(32\times32\) position grid. We divide scale into 3 coarse bins and orientation into 4, and hold out combinations whose bin indices sum to an odd number. This reserves 120 centered images for the composition shift. For each seed, we split the remaining centered images into 96 training and 24 ID validation images. For the position and joint shifts, we draw a fixed uniform sample of 1500 off-center images per shift without replacement.

\paragraph{Model and training.} The autoencoder has a convolutional encoder with two downsampling blocks and base width 32, a complex map \(G_\phi\) with two split-ELU layers of hidden width 128, and a convolutional decoder mirroring the encoder. The latent has \(d=1\) complex coordinate and the map has \(m=16\) complex outputs. We train baseline autoencoders with Adam, learning rate \(10^{-3}\), 1000 epochs, batch size 256, and gradient clipping at norm 1.0. We train each model by minimizing per-pixel binary cross-entropy.

\paragraph{Scores and metrics.} We compute both scores on the same images for each checkpoint. For the combined score, we take the base-10 logarithm of each score after adding \(10^{-12}\), standardize each feature using the 24 ID validation images of that checkpoint, and sum the two standardized values. AUROC and FPR95 use the full evaluation sets. FPR95 uses the highest observed threshold that retains at least 95\% of the OOD examples. We use stepwise average precision for the area under the precision--recall curve and balance the class sizes by averaging over 100 random draws of 24 OOD images without replacement, using all 24 ID validation images for each draw. We then summarize each metric across the three checkpoints.

\subsection{Experiment 3: Gabor atoms and complex multiplication}

\paragraph{Data.} Each signal contains 64 samples of the atom in Section~\ref{sec:gabor}, with \(t_0=32\), \(\sigma=64/6\), and carrier \(\omega=0.3\), multiplied by \(\zeta=ae^{i\varphi}\). Amplitude takes 6 evenly spaced values in \([0.5,1.5]\), and phase takes 40 evenly spaced values in \([0,2\pi)\). The same checkerboard rule as in Experiment~2 reserves 120 of the 240 combinations for evaluation. The other 120 supply 96 training and 24 validation signals per seed.

\paragraph{Model and training.} The autoencoder uses a 1D convolutional encoder with two downsampling blocks and base width 32, a complex map \(G_\phi\) with two split-ELU layers of hidden width 64, and a decoder mirroring the encoder. The latent dimension is \(d=1\) and the map output width is \(m=16\), except in the width sweep. We compare AE, AE+Orth with an angular-only orthogonality penalty, VICReg-AE with the VICReg variance and covariance penalties on the map features \citep{bardes2022vicreg}, and CR-AE. AE+Orth averages \(\langle A_j,B_j\rangle^2/(\|A_j\|_2^2\|B_j\|_2^2+10^{-8})\) over input pairs and samples. Experiment~4 uses the same angular penalty. We use Adam with learning rate \(10^{-3}\), 800 epochs, batch size 256, and gradient clipping at norm 1.0. For CR and orthogonality, the penalty weight is zero for the first 20\% of epochs, ramps linearly to 0.1 over the next 30\%, and stays at 0.1 thereafter. The five-seed comparison uses a maximum weight of 0.1 for VICReg. The width sweep uses \(m\in\{8,16,32\}\) with three seeds.

\paragraph{Equivariance metric.} We center the encoder codes over the full 240-signal grid and exclude codes below the 25th percentile in magnitude from both anchors and targets. We pair seen-combination anchors with held-out targets. For each pair we compare \(z_j\) with \((\zeta_j/\zeta_i)z_i\). For each checkpoint, we report the smaller mean wrapped phase error over the two conventions \(g\) and \(\bar g\). The magnitude error is the absolute discrepancy in predicted magnitude divided by \(\max(|z_j|,10^{-6})\), averaged over pairs.

\paragraph{Conformality metric.} We compute the conformality gap from the two Jacobian columns of \(G_\phi\) at each encoded point. The five-seed comparison uses the same fixed set of 24 seen combinations and all 120 held-out combinations. The width sweep uses each checkpoint's own validation split for the ID estimate. The five-seed tables report population standard deviations across checkpoints.

\subsection{Experiment 4: conformal image warping}

\paragraph{Domain and split.} We sample 320 supervised coordinates uniformly from \([-0.82,-0.12]\times[-0.82,0.82]\). The strict protocol also samples 768 regularizer points from this observed strip. Evaluation uses a fixed \(128\times128\) grid over \([-0.82,0.82]^2\), restricted to the unseen region \(\operatorname{Re}z>-0.12\).

\paragraph{Model and training.} The coordinate predictor has three width-64 \(\tanh\) hidden layers, a two-dimensional output, and an identity skip; the learned residual branch is scaled by \(0.5\). We fit the landmarks by coordinate MSE and train for 1400 full-batch epochs with Adam, initial learning rate \(2\times10^{-3}\), and cosine decay to \(2\times10^{-5}\). CR and orthogonality use a 15\% zero-weight warmup, a 25\% linear ramp, and final weight \(0.1\). Results use five paired runs.

\paragraph{Rendering and metrics.} We construct a deterministic RGB texture from multiscale sinusoids and asymmetric Gaussian landmarks. The target and predicted backward-coordinate fields render images by bilinear sampling with border padding. We average Euclidean endpoint error in normalized coordinates over the held-out region and compute PSNR and mean absolute pixel error on the same region. The finite-angle test maps triangles of side length \(0.035\), initial angle \(60^\circ\), and six orientations spaced \(30^\circ\) apart. We average the absolute change over these orientations and a subsample of held-out grid centers.

\paragraph{Controls and robustness.} The non-conformal control adds \(0.24\bar z\) to the polynomial target and uses the same protocol. The standard deviations across seeds for the baseline and MLP+CR are \(0.0071\) and \(0.0157\) for endpoint error, and \(0.58\) and \(0.34\) dB for PSNR. Across the 15 fits to the holomorphic target, mean finite-angle error has Spearman correlation \(\rho=.85\) with endpoint error and \(\rho=-.80\) with PSNR. In a separate variant with regularizer points sampled across the whole canvas, we test 80, 160, and 320 landmarks. CR lowers endpoint and angle errors and raises PSNR in all 15 paired runs.

\subsection{Additional results and figures}

\begin{table*}[!htbp]
\caption{Experiment~1 exterior MSE gain versus radius, mean \(\pm\) standard deviation of the MLP-to-MLP+CR MSE ratios over three runs.}
\label{tab:exp1-distance}
\centering
\small
\setlength{\tabcolsep}{7pt}
\begin{tabular}{lccccc}
\toprule
Target & \(|z|=2.25\) & \(|z|=2.5\) & \(|z|=3.0\) & \(|z|=4.0\) & \(|z|=5.0\) \\
\midrule
\(\sin z\) & \(6.16\!\pm\!0.34\) & \(2.69\!\pm\!0.16\) & \(1.48\!\pm\!0.05\) & \(1.09\!\pm\!0.01\) & \(1.02\!\pm\!0.00\) \\
\(e^z\) & \(5.34\!\pm\!0.36\) & \(2.11\!\pm\!0.10\) & \(1.27\!\pm\!0.03\) & \(1.04\!\pm\!0.00\) & \(1.00\!\pm\!0.00\) \\
\(1/(z-0.5)\) & \(50.9\!\pm\!35.0\) & \(74.8\!\pm\!44.6\) & \(33.7\!\pm\!4.84\) & \(18.9\!\pm\!2.93\) & \(14.4\!\pm\!2.45\) \\
\(z+1/z\) & \(126.6\!\pm\!84.2\) & \(68.7\!\pm\!8.01\) & \(23.3\!\pm\!0.65\) & \(11.1\!\pm\!0.60\) & \(8.13\!\pm\!0.51\) \\
\bottomrule
\end{tabular}
\end{table*}

\begin{figure}[!htbp]
\centering
\includegraphics[width=0.76\linewidth]{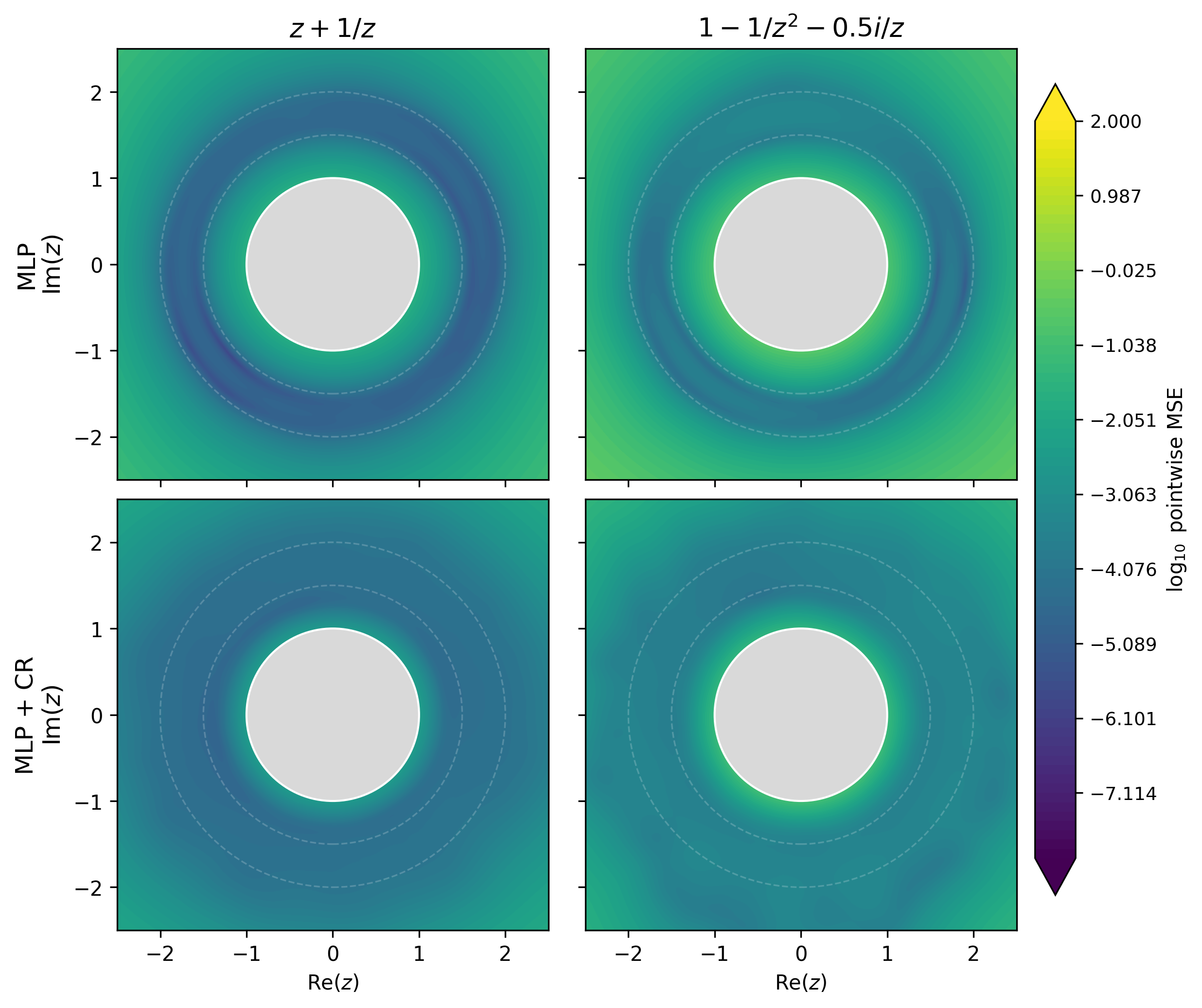}
\caption{Pointwise prediction error (\(\log_{10}\) MSE) for a cylinder-flow potential and a complex velocity field with circulation. Rows compare MLP and MLP+CR. Dashed circles mark the training annulus, and the gray disk masks the solid cylinder.}
\label{fig:exp1-physics}
\end{figure}

\begin{table}[htbp]
\caption{Exterior MSE gain (MLP / MLP+CR) after moving the training annulus; ratio of mean MSE over three runs.}
\label{tab:exp1-splits}
\centering
\small
\begin{tabular}{lccc}
\toprule
Target & \([1,1.5]\) & \([1.5,2]\) & \([1.75,2]\) \\
\midrule
\(\sin z\) & \(1.44\times\) & \(1.67\times\) & \(2.37\times\) \\
\(e^z\) & \(1.11\times\) & \(1.64\times\) & \(1.75\times\) \\
\(1/(z-0.5)\) & \(38.9\times\) & \(31.3\times\) & \(7.00\times\) \\
\(z+1/z\) & \(63.8\times\) & \(25.5\times\) & \(17.3\times\) \\
\bottomrule
\end{tabular}
\end{table}

\begin{table}[htbp]
\caption{Full-circle ID validation conformality gap across complex-map widths in Experiment~3, mean \(\pm\) standard deviation over three seeds.}
\label{tab:exp3-width}
\centering
\small
\begin{tabular}{lccc}
\toprule
Model & \(m=8\) & \(m=16\) & \(m=32\) \\
\midrule
VICReg-AE & \(0.2920\pm0.0266\) & \(0.2955\pm0.0458\) & \(0.1918\pm0.0441\) \\
CR-AE & \(\mathbf{0.0040\pm0.0021}\) & \(\mathbf{0.0055\pm0.0014}\) & \(\mathbf{0.0049\pm0.0010}\) \\
\bottomrule
\end{tabular}
\end{table}

\clearpage
\section{Computational details}
\label{app:compute}

\subsection{Exact Jacobian implementation}

All parameters, activations, and losses are stored as real-valued tensors. We implement multiplication by \(i\) as \((u,v)\mapsto(-v,u)\). For a batch of size \(N\), we compute
\[
J_G(z)=D G_\phi(z)\in\mathbb R^{2m\times 2d}
\]
with batched reverse-mode automatic differentiation, \texttt{vmap(jacrev(G\_phi))}. In the autoencoder experiments, we differentiate only the latent map \(G_\phi\) at \(z=E_\theta(x)\). We compute the CR residual and the orthogonality penalty from the paired columns of this Jacobian.

Reverse mode requires one vector--Jacobian product per output coordinate, giving \(2m\) passes. Forward mode requires one Jacobian--vector product (JVP) per input coordinate, giving \(2d\) JVPs. Choosing the mode with fewer passes gives a count of \(\min\{2d,2m\}\), provided that both modes support differentiation through the penalty. The batched Jacobian contains \(4Nmd\) real entries. Therefore computing either Jacobian-based penalty from this matrix costs \(O(Nmd)\).

At \(d=3\) and \(m=16\), forward mode requires six JVPs and reverse mode requires 32 vector--Jacobian products.

\subsection{Measured training overhead}

For a dSprites configuration with \(d=3\), \(m=16\), and batch size 1024, CR training took about \(1.4\times\) the baseline training time on an NVIDIA RTX A5000. In an end-to-end Apple MPS benchmark with batch size 256 and \(m=16\), the CR-to-baseline step-time ratio ranged from \(1.33\) to \(1.35\) as \(d\) increased from 1 to 32. In a separate CPU benchmark of the penalty and its parameter gradient, at batch size 256 and \(d=1\), reverse mode took \(8.1\), \(39.0\), and \(166.6\,\mathrm{ms}\) at \(m=16\), 64, and 256. Forward mode took \(2.0\), \(3.0\), and \(4.4\,\mathrm{ms}\) in the same settings.

\subsection{Stochastic residual estimation ablation}
\label{app:stochastic-estimation}

We separately tested a stochastic estimator to see whether the CR penalty and its parameter gradient could be computed faster for larger maps. We compared the computation time, penalty values, and gradient directions with those obtained from the full Jacobian. The experiments use exact Jacobians.

The exact penalty, sums the squared CR errors over all coordinate directions. The stochastic method samples a few random directions and computes derivatives along them using JVPs. For each direction, it compares two quantities: the derivative along the direction multiplied by \(i\), and the original directional derivative multiplied by \(i\). Then the squared \(L^2\) norm gives the CR error along that direction. Averaging these errors with the normalization below gives an estimate of the full penalty. The estimate varies with the sampled directions, and its expected value equals the exact penalty.

Let \(\mathcal I_d\) and \(\mathcal I_m\) denote the input and output complex structures. Define
\[
\Delta_z=J_G(z)\mathcal I_d-\mathcal I_m J_G(z).
\]
Let \(E_j=B_j-\mathcal I_m A_j\). The two columns of \(\Delta_z\) for coordinate \(j\) are \(E_j\) and \(-\mathcal I_m E_j\). Thus,
\[
\|\Delta_z\|_F^2=2\sum_{j=1}^d\rho_j(z),
\qquad
\mathcal L_{\mathrm{CR}}
=\frac{1}{2md}\mathbb E_x\big[\|\Delta_z\|_F^2\big],
\]
with \(z=x\) for the predictor and \(z=E_\theta(x)\) for an autoencoder. For each sample \(n\), we draw \(q\) independent vectors \(v_{n,\ell}\in\mathbb R^{2d}\) with \(\mathbb E[v_{n,\ell}v_{n,\ell}^\top]=I_{2d}\). A random-vector estimator of the penalty for the batch is
\begin{equation}
\label{eq:cr-stochastic}
\widehat{\mathcal L}_{\mathrm{CR}}
=\frac{1}{2mdNq}\sum_{n=1}^{N}\sum_{\ell=1}^{q}
\left\|J_G(z_n)(\mathcal I_d v_{n,\ell})
-\mathcal I_m J_G(z_n)v_{n,\ell}\right\|_2^2.
\end{equation}
Therefore its expectation over the random vectors equals the exact batch penalty in \eqref{eq:cr-residual}. The estimator uses \(2q\) directional products per input, which can be batched.

In the CPU benchmark, the mean estimate over 30 draws differs from the exact penalty by at most \(0.53\%\) across tested settings. With four directions, the estimated parameter gradient has mean cosine similarity \(0.9835\) with the exact gradient at \(d=32,m=256\) and \(0.9999\) at \(d=1,m=16\). At \(d=1\), evaluating the penalty and its gradient with four directions is \(3.4\times\) as fast as the reverse-mode calculation at \(m=64\) and \(13\times\) as fast at \(m=256\). These benchmarks measure cost and gradient agreement. The effect of the estimator on trained models remains open.

\subsection{Normalization and regularization strength}

Equation~\eqref{eq:cr-residual} gives twice the mean squared entry of the real CR residual. At initialization and fixed \(m=16\), as \(d\) increases from 1 to 32, the residual falls approximately as \(d^{-0.89}\), and the ratio of the map-parameter gradient norms for the penalty and reconstruction falls as \(d^{-0.97}\) (\(R^2=0.99\)). At a fixed weight, the penalty is therefore weaker relative to reconstruction at initialization for larger \(d\) in this benchmark.

\end{document}